\documentclass[conference]{IEEEtran}
\IEEEoverridecommandlockouts
\usepackage{times}
\usepackage[numbers,sort&compress]{natbib}
\usepackage{multicol}
\usepackage{graphicx}
\usepackage{flafter}
\usepackage{amsmath,amssymb,amsthm}
\usepackage{booktabs}
\usepackage{array}
\usepackage{stfloats}
\usepackage{microtype}
\usepackage{tikz}
\usetikzlibrary{arrows.meta,positioning,calc}
\usepackage[bookmarks=true]{hyperref}
\hypersetup{
  hidelinks,
  pdfauthor={Zihao Li, Xihe Shao, Zihan Liu, Muqing Jiang, Ranpeng Qiu, Yincong Chen, Yusen Xie, Guoqiang Ren, Weiming Zhi},
  pdftitle={RoboWeave: A Probabilistic Neural Skill Graph for Continual Decoupled Manipulation},
  pdfsubject={},
  pdfkeywords={}
}
\graphicspath{{figures/}}
\newcommand{\method}{RoboWeave}
\newcommand{\runin}[1]{\noindent\textbf{#1}\quad}

\newcommand{\T}{\mathcal{T}}

\begin{document}
\bstctlcite{rss:authorformat}
\title{\vspace*{-12pt}RoboWeave: A Probabilistic Neural Skill Graph for Continual Decoupled Manipulation\vspace{-9pt}}
\author{\IEEEauthorblockN{Zihao Li$^{1,2,*}$\quad Xihe Shao$^{2,3,*}$\quad Zihan Liu$^4$\quad Muqing Jiang$^4$\quad Ranpeng Qiu$^2$\\
Yincong Chen$^2$\quad Yusen Xie$^2$\quad Guoqiang Ren$^2$\quad Weiming Zhi$^1$}
\IEEEauthorblockA{\small $^1$The University of Sydney\quad $^2$ZENO AI\\
\small $^3$Zhejiang University\quad $^4$Carnegie Mellon University}}
\makeatletter
\def\ps@sharedfirst{\ps@IEEEtitlepagestyle
  \def\@oddfoot{\hfil\normalfont\footnotesize $^{*}$Zihao Li and Xihe Shao contributed equally to this work and share first authorship.\hfil}%
  \let\@evenfoot\@oddfoot}
\makeatother
\IEEEaftertitletext{
\begingroup
\vspace{-14pt}
\centering
\includegraphics[width=0.89\textwidth]{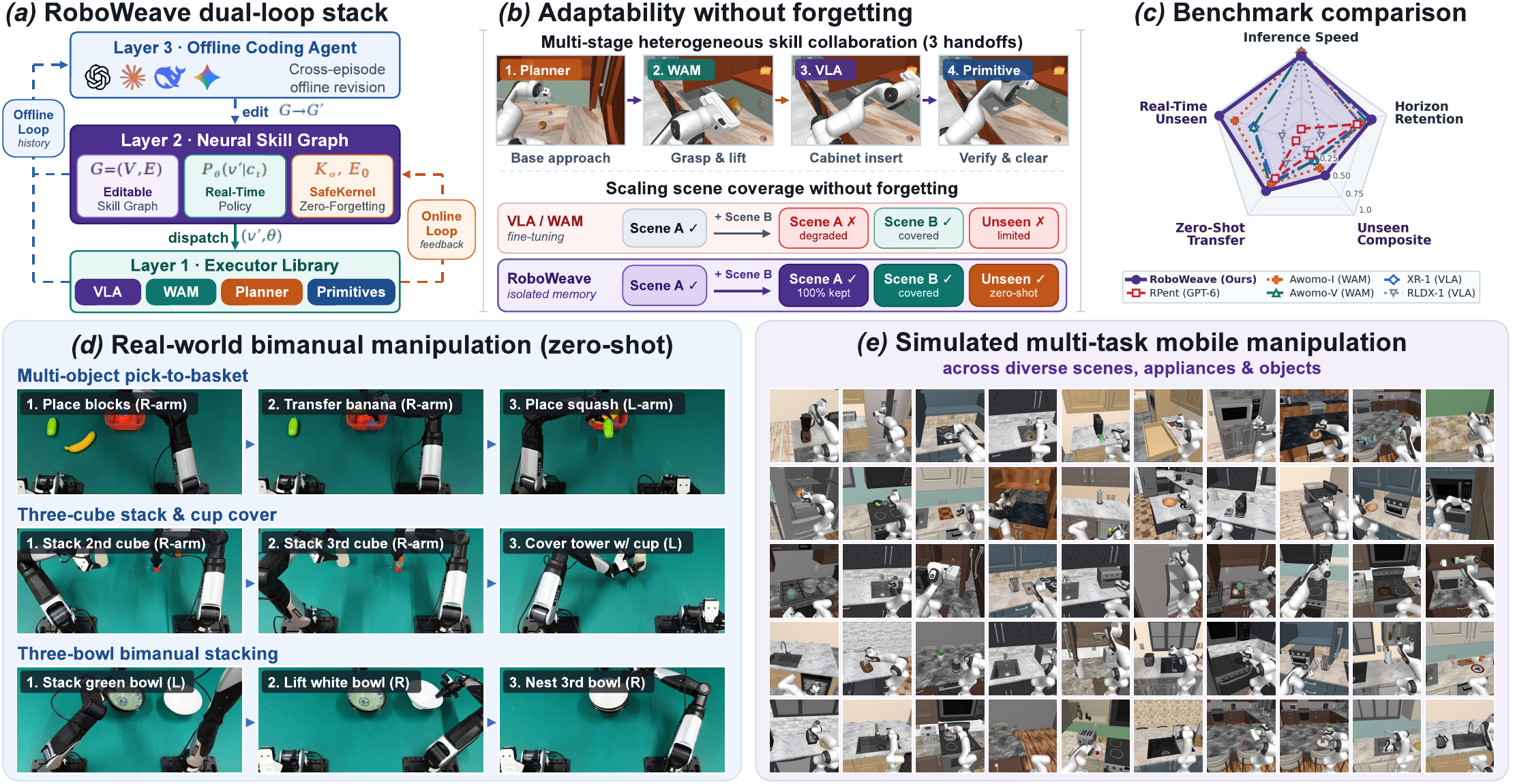}\par
\makeatletter
\def\@captype{figure}
\makeatother
\setlength{\abovecaptionskip}{2pt}
\caption[Skill composition with \method{}]{\textbf{Skill composition with \method{}.}
(a)~Offline coding agents revise the skill graph while online experience updates the fast local transition policy.
(b)~Multi-stage execution combines planner, WAM, VLA, and primitive skills while SafeKernel preserves earlier skill decisions.
(c)~Summary across speed, retention, transfer, and unseen multi-stage tasks.
(d)~Zero-shot real-world bimanual deployments and (e)~simulated RoboCasa365 kitchen tasks.}
\label{fig:teaser}
\vspace{2pt}
\par
\endgroup
}
\maketitle
\thispagestyle{sharedfirst}

\begin{abstract}
End-to-end visuomotor policies provide strong reactive control, yet fine-tuning one policy sequentially across tasks causes catastrophic forgetting. Conversely, cloud language-model agents can compose modular tools, but their decoding latency and token cost make closed-loop physical interaction slow and brittle. We present \method{}, a skill-graph composition framework that connects an offline coding agent with a frozen library of visuomotor policies, motion planners, and geometric primitives. Rather than retraining motor weights or querying language models online, \method{} runs a single-pass boundary transition policy over onboard RGB-D, proprioception, and brief history to select the next valid skill and bounded parameters, protecting active contact while enabling recovery. To adapt across sequential phases without forgetting, we introduce SafeKernel, a continual memory using compact radial kernels over fixed state embeddings. It routes familiar states to frozen per-phase LoRA experts, falls back to an unbiased base policy on unseen scenes, and clamps local update radii before reaching conflicting archived decisions. Under the same conflict rule, inseparable states escalate to offline graph edits that leave archived skill menus unchanged. Across sequential RoboCasa365 splits, ablations, and zero-shot real-world bimanual rollouts, \method{} reaches 66.7\% success at zero API tokens, keeps 100\% archived retention with stable held-out performance, and runs 2.6$\times$--10.0$\times$ faster than cloud agents.

\end{abstract}
\IEEEpeerreviewmaketitle

\linespread{0.965}
\setlength{\floatsep}{7pt plus 1pt minus 1pt}
\setlength{\textfloatsep}{6pt plus 1pt minus 1pt}
\AddToHookNext{shipout/after}{\global\setlength{\dbltextfloatsep}{5.5pt plus 1pt minus 1pt}}
\setlength{\intextsep}{5pt plus 1pt minus 1pt}
\setlength{\abovedisplayskip}{3.5pt plus 1pt minus 1pt}
\setlength{\belowdisplayskip}{3.5pt plus 1pt minus 1pt}
\setlength{\abovedisplayshortskip}{2pt plus 1pt minus 1pt}
\setlength{\belowdisplayshortskip}{2pt plus 1pt minus 1pt}
\makeatletter
\def\section{\@startsection{section}{1}{\z@}{1.0ex plus 0.4ex minus 0.2ex}{0.55ex plus 0.15ex}{\normalfont\normalsize\centering\scshape}}
\def\subsection{\@startsection{subsection}{2}{\z@}{0.85ex plus 0.3ex minus 0.15ex}{0.35ex plus 0.1ex}{\normalfont\normalsize\itshape}}
\makeatother
\AddToHook{env/table/begin}{%
  \setlength{\topsep}{1pt plus 1pt minus 1pt}%
  \setlength{\abovecaptionskip}{2pt}%
}
\AddToHook{env/table*/begin}{%
  \setlength{\topsep}{1pt plus 1pt minus 1pt}%
  \setlength{\abovecaptionskip}{2pt}%
}

\section{Introduction}
\label{sec:introduction}

Generalist robots must coordinate navigation, grasping, articulation, and placement across diverse scenes~\cite{nasiriany2024robocasa,nasiriany2026robocasa365} while learning new tasks without forgetting earlier ones.

Existing paradigms each solve only part of this problem. End-to-end vision--language--action (VLA) and world--action models (WAM)~\cite{black2025pi0,fan2025xr1,kim2026rldx1,awomo2026report} handle contact-rich manipulation well, yet adapting one shared backbone sequentially with low-rank adapters~\cite{hu2022lora} or continual regularizers~\cite{kirkpatrick2017ewc,wang2023olora} risks cross-task forgetting and locks the robot to a single policy family. Language-model agents and programmatic skill frameworks~\cite{liang2022code,gao2026hexashell,chen2026gap,shi2026psn,li2026resync} can orchestrate geometric planners and primitives~\cite{sundaralingam2023curobo,murali2026graspgen}, but they typically rely on hand-coded transitions or slow online autoregressive decoding. Modular continual learners~\cite{lopezpaz2017gem,wang2022l2p} and temporal option frameworks~\cite{sutton1999options,colledanchise2017bt,huang2019ntg} separate high-level selection from low-level control, but have not paired a human-readable skill graph with a fast single-pass transition policy and safe offline structural edits.

\begin{figure*}[t]
\centering
\includegraphics[width=0.89\textwidth]{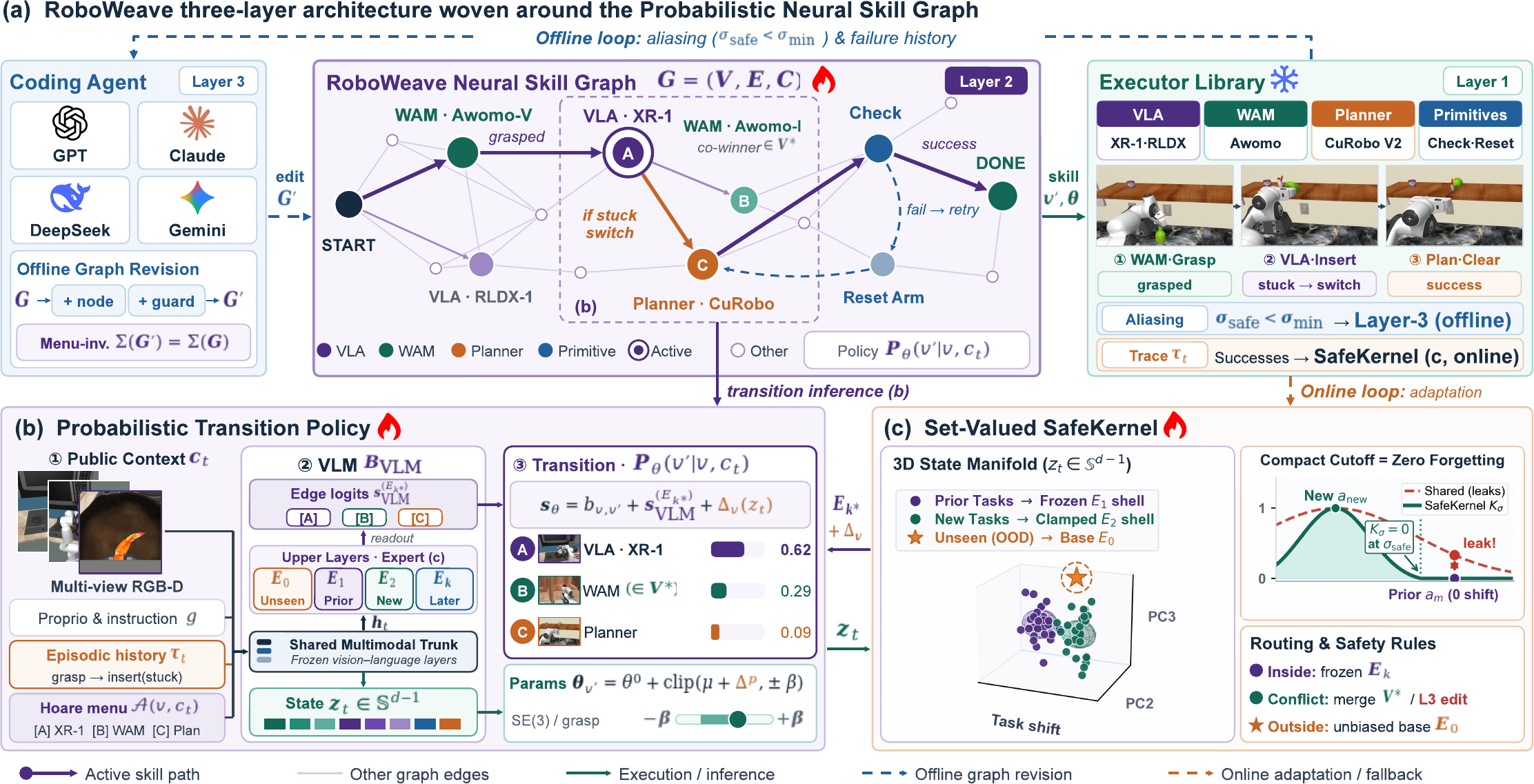}
\vspace{-6pt}
\caption{\textbf{Overview of the \method{} three-layer framework.} (a)~Online, Layer~2 executes frozen Layer-1 skills on skill graph $\mathcal{G}=(\mathcal{V},\mathcal{E},\mathcal{C})$ via transition policy $P_\theta$, while offline Layer~3 edits graph rules when local separation fails ($\sigma_{\mathrm{safe}}<\sigma_{\min}$) without altering archived skill menus. (b)~At each skill boundary, a single forward pass encodes onboard observations $c_t$, execution history $\tau_t$, and valid candidate skills $\mathcal{A}(v,c_t)$ into unit-sphere embedding $z_t\in\mathbb{S}^{d-1}$ to score outgoing edges and predict bounded skill parameters without text generation. (c)~SafeKernel stores successful states as anchors $a_m$ on $\mathbb{S}^{d-1}$ with compact radial kernels $K_\sigma$ and residual offsets $\Delta_v$, routing known tasks to frozen per-phase experts $E_k$ and unseen scenes to the base policy $E_0$.}
\label{fig:architecture}
\vspace{-5pt}
\end{figure*}

We introduce \method{}, a three-layer framework built on a readable probabilistic skill graph (Figs.~\ref{fig:teaser} and~\ref{fig:architecture}). Keeping low-level skills frozen lets robots combine complementary VLAs, WAMs, and planners without joint retraining. \method{} learns a single-pass boundary transition policy, isolates continual updates in SafeKernel via compact radial weighting kernels over Euclidean state-embedding distances, and delegates persistent ambiguities to an offline coding agent. We evaluate it on sequential RoboCasa365 splits and real bimanual tasks.

\section{Related Work}
\label{sec:related-work}

\runin{Embodied models and continual adaptation.}
Pretrained VLA and WAM policies~\cite{black2025pi0,fan2025xr1,kim2026rldx1,awomo2026report} excel at manipulation on RoboCasa~\cite{nasiriany2024robocasa,nasiriany2026robocasa365}, while modular skill reuse~\cite{xue2024lsp,zhai2026skillvla} composes skills across long-horizon tasks. Sequentially fine-tuning shared motor weights with LoRA~\cite{hu2022lora} causes forgetting, motivating regularization~\cite{kirkpatrick2017ewc}, episodic constraints~\cite{lopezpaz2017gem}, prompt pools~\cite{wang2022l2p}, and orthogonal adapters~\cite{wang2023olora}. \method{} freezes motor policies and isolates continual learning in a transition policy.

\runin{Policy switching, skill graphs, and agent harnesses.}
Options~\cite{sutton1999options}, behavior trees~\cite{colledanchise2017bt}, neural task graphs~\cite{huang2019ntg}, and affordances~\cite{ahn2022saycan} structure modular control alongside planners and grasp generators~\cite{sundaralingam2023curobo,murali2026graspgen}. Recent harnesses orchestrate heterogeneous policies via memory bridges~\cite{huang2026roboharness,zhang2026rpent} or switch VLAs stepwise~\cite{das2026swap,das2026asyncmixvla}, while coding agents write or repair programs, graphs, and critics~\cite{liang2022code,liu2023reflect,gao2026hexashell,chen2026gap,shi2026psn,li2026resync,ding2026zetta,sun2026reskill}. Rather than online decoding or decoupled graph edits, \method{} pairs a single-pass VLM transition policy~\cite{qwen35omni} at skill boundaries with one conflict rule linking local memory to menu-preserving edits.

\section{Problem Statement and Hypotheses}
\label{sec:problem}

We consider continual multi-stage manipulation across sequential phases $\T_1, \dots, \T_K$, where phase $k$ trains only on $\T_k$ without replaying earlier data. Given a frozen Layer-1 skill library $\mathcal{L}$ of pretrained VLAs, WAMs, planners, and primitives alongside an offline coding agent, we design a fast Layer-2 transition policy (Fig.~\ref{fig:architecture}a) that composes skills from onboard observations, adapts across phases without forgetting, and supports safe offline edits without privileged state or online LLM queries.

\runin{Observations and metrics.}
At each boundary, the transition policy observes onboard context $c_t$: RGB-D images, proprioception, execution history $\tau_t$, and task instruction $g$. We measure held-out per-split success, backward transfer $\mathrm{BWT}$~\cite{lopezpaz2017gem}, and \emph{archived decision retention}, the fraction of archived training decisions that keep a valid winning skill after later phases. Section~\ref{sec:experiments} tests three hypotheses via \textbf{Q1}--\textbf{Q5}.

\runin{H1 (Boundary-level switching and composition).}
Whether switching between frozen heterogeneous controllers helps or hurts depends on the physical state. Interrupting closed-loop policies mid-contact degrades manipulation, whereas single-pass skill selection at natural boundaries combines initial choice, self-loops, and stall recovery to beat single policies and online agents at zero tokens when exits separate stalls from slow convergence.

\runin{H2 (Continual adaptation without forgetting).}
Isolating continual updates in a boundary transition policy with SafeKernel's compact local memory over fixed embeddings guarantees 100\% archived decision retention by construction, retains held-out prior-phase performance better than fine-tuning a motor policy or shared adapter, and preserves zero-shot fallback on unseen splits until conflicts crowd the embedding space.

\runin{H3 (Offline graph repair and real-world transfer).}
When visually similar states require opposite actions and cannot be separated locally, execution history and menu-preserving offline edits resolve collisions without regressions, with larger gains under higher overlap, while onboard-context selection transfers zero-shot to real bimanual hardware.

\section{Methodology}
\label{sec:method}

\subsection{Overview and Design Intuition}
\label{sec:overview}

Consider grasping a pan and placing it into a cabinet (Fig.~\ref{fig:architecture}a). A WAM may grasp the pan reliably yet stall mid-contact when the cabinet geometry shifts, after which a VLA or motion planner can finish the placement, provided the handoff happens at a natural skill boundary rather than interrupting active contact. Supporting such multi-skill execution while learning new tasks continually without cloud latency motivates separating the system into three layers.

\runin{Frozen skill library (Layer~1).}
Rather than fine-tuning shared motor weights across tasks, every low-level skill in $\mathcal{L}$ remains permanently frozen behind a common interface.

\runin{Fast transition policy and local memory (Layer~2).}
At each skill boundary, a vision--language transition policy scores valid next skills in one forward pass without text generation. All continual learning lives in Layer~2 via SafeKernel, which clusters successful state embeddings per node on a unit sphere, routes familiar states to frozen experts with compact local corrections, and falls back to an unbiased base policy on unseen scenes.

\runin{Offline graph editing (Layer~3).}
When visually similar states require opposite actions and cannot be separated locally, Layer~2 logs the conflicting failures so an offline coding agent can revise transition guards or add recovery branches between phases, accepting an edit only if archived states still see the exact same candidate skills.

\subsection{Boundary Transition Policy over a Skill Graph}
\label{sec:macro_exec}

\method{} organizes the frozen Layer-1 skills as a directed, human-readable skill graph $\mathcal{G}=(\mathcal{V},\mathcal{E},\mathcal{C})$. Each node $v\in\mathcal{V}$ wraps one skill along with an interface contract $\mathcal{C}_v$ specifying a short text description, applicability preconditions, exit conditions, and valid parameter limits when the skill takes continuous arguments such as grasp or clearance offsets. Each directed edge $(v\to u)\in\mathcal{E}$ stores a boolean guard condition and a prior bias $b_{v,u}$. Given the current node $v$ and onboard context $c_t$, evaluating preconditions and edge guards filters the legal next-skill menu $\mathcal{A}(v,c_t)$.

Every precondition, edge guard, and termination check relies solely on onboard sensor observables without simulator oracles: gripper state indicates whether an object is held, RGB-D detections check target visibility, and execution history $\tau_t$ summarizes completed stages. Once selected, a skill runs without interruption until one of four boundaries occurs: a completed grasp or release transition, a sustained stall where both robot and visual motion cease, the per-skill step limit, or an immediate refusal before moving if a precondition or motion plan fails, leaving any active neural policy state intact. Allowing self-loop edges lets a well-performing policy continue across boundaries rather than forcing unnecessary switches.

At each boundary, the transition policy formats onboard context $c_t$ and the descriptions of candidate skills in $\mathcal{A}(v,c_t)$ as a short multiple-choice prompt mapping each option to one letter token. A vision--language model~\cite{qwen35omni} encodes this prompt and RGB-D views in one forward pass, reading next-token logits at the option positions for all candidate scores alongside state embedding $z_t\in\mathbb{S}^{d-1}$ (Section~\ref{sec:safekernel}). Comparing $z_t$ to archived states at node $v$ via radial kernel $K_\sigma$ picks the active expert $E^\star$: if the highest similarity exceeds a threshold, it activates that anchor's frozen phase expert $E_k$; otherwise it falls back to the untrained base policy $E_0$. Each legal candidate $u\in\mathcal{A}(v,c_t)$ is scored as
\begin{equation}
  s_t(u) = b_{v,u} + \ell_{E^\star}(u) + \Delta_{v,u}(z_t),
  \label{eq:edge_prob}
\end{equation}
summing graph prior $b_{v,u}$, expert logit $\ell_{E^\star}(u)$, and local memory correction $\Delta_{v,u}(z_t)$ from SafeKernel. These scores induce transition policy $P_\theta(\cdot\mid v,c_t)$ via softmax sampling during training and greedy selection $\arg\max_{u\in\mathcal{A}(v,c_t)} s_t(u)$ at test time with zero autoregressive decoding. For parametric skills such as planners or geometric primitives, the same expert and local memory predict clipped parameter offsets within valid workspace bounds, as in Fig.~\ref{fig:architecture}b.

\subsection{Continual Adaptation with SafeKernel}
\label{sec:safekernel}

\runin{Consistent state embeddings and node-scoped clustering.}
To avoid representation drift across task phases, continual updates adapt only lightweight upper-layer LoRA experts while keeping the shared feature extractor unchanged. At each boundary, we apply a fixed linear projection to its hidden feature, concatenate normalized proprioception and stage progress, and $\ell_2$-normalize onto the unit sphere to obtain $z_t\in\mathbb{S}^{d-1}$.

Rather than defining distances directly over raw tasks, we compute Euclidean distance $\|z-a_m\|_2$ in the fixed embedding space $\mathbb{S}^{d-1}\subset\mathbb{R}^d$ only against anchors $a_m$ at the \emph{same} node $v$, where metric geometry holds and stages stay decoupled (Fig.~\ref{fig:architecture}c). Similar scenes from the same task cluster around their frozen expert $E_k$, distinct tasks separate, and unseen scenes fall in empty regions handled by base $E_0$.

\runin{Positive-only local updates and radius clamping.}
During training, each executed decision is credited by episode outcome and partial progress against a running per-node baseline. Only above-average wins add a local patch $(a_j,\delta_j,\sigma_j)$ at node $v$, recording state embedding $a_j$, bounded winning-edge boost $\delta_j$ along with any parameter offset, and safe influence radius $\sigma_j$. Summing active patches yields the local correction $\Delta_v(z)$ in Eq.~\eqref{eq:edge_prob}, while radius clamping keeps new patches isolated:
\begin{equation}
  \begin{aligned}
    \Delta_v(z) &= \sum_j K_{\sigma_j}(\|z-a_j\|_2)\,\delta_j,\\
    \sigma_{\mathrm{safe}} &= \min\{\sigma_{\mathrm{base}},\, \rho\,d_{\min}\},
  \end{aligned}
  \label{eq:safekernel}
\end{equation}
where $K_\sigma(r)$ is a smooth radial weighting kernel (a shifted, truncated Gaussian) decaying from $1$ at $r=0$ to \emph{exact zero} for all $r\ge\sigma$, guaranteeing zero influence beyond radius $\sigma$ (Fig.~\ref{fig:architecture}c). At phase end, we fit a small LoRA expert~\cite{hu2022lora} on the transition policy's upper layers using that phase's winning transitions, then permanently freeze the expert alongside its archived anchors and outcomes.

Multiple skills can often solve the same state, such as two policies that both complete a grasp. Each archived anchor $a_m$ therefore records all skills verified to succeed there. A new patch conflicts with $a_m$ only if it boosts an unverified rival above the highest-scoring verified skill at $a_m$. Letting $d_{\min}$ be the distance at node $v$ to the nearest conflicting anchor, or $\infty$ if none exists, Eq.~\eqref{eq:safekernel} clamps the patch radius below default reach $\sigma_{\mathrm{base}}$ with safety factor $\rho\in(0,1)$ so the kernel vanishes strictly before reaching any conflict, while compatible patches never shrink the top verified skill's lead.

\runin{Archived retention vs.\ unseen-layout generalization.}
Because the graph, shared embeddings, and past experts remain unchanged, Eq.~\eqref{eq:safekernel} keeps every archived anchor assigned to its original expert with a valid top-ranked skill, yielding 100\% archived decision retention by construction, whereas retention on \emph{unseen} layouts is tested empirically in Table~\ref{tab:continual}. When crowding forces $\sigma_{\mathrm{safe}}<\sigma_{\min}$, SafeKernel escalates the conflict to offline Layer~3.

\subsection{Offline Graph Repair and Boundary-Switching Trade-Offs}
\label{sec:aliasing}

\runin{Handling ambiguous states via history and offline edits.}
A stalled insertion can look nearly identical in a single camera frame to a first approach, causing conflicting actions to collide when $\sigma_{\mathrm{safe}}<\sigma_{\min}$. Including execution trace $\tau_t$ resolves many retry ambiguities by distinguishing prior attempts from fresh starts. Persistent conflicts export keyframes, traces, and rejected patches to an offline coding agent in Layer~3. Rather than emitting arbitrary scripts, Layer~3 is limited to three structured operations: inserting an observation node, splitting an edge with a refined boolean guard, or adding a recovery branch from existing Layer-1 skills. Edits are also checked so they never weaken skill contracts or hard-code task identifiers or fixed world coordinates, keeping revisions general across layouts.

To prevent regressions on earlier skills, an edit $\mathcal{G}\to\mathcal{G}'$ must satisfy two further checks. First, every archived state keeps the exact same ordered candidate list, descriptions, and edge priors, which guarantees identical embeddings, experts, and scores in Eq.~\eqref{eq:edge_prob} and preserves 100\% archived retention while allowing new branches to trigger elsewhere. Second, the edit must achieve a net gain on paired current-phase training rollouts with zero prior-phase replay.

\runin{Why boundary commitment matters.}
Combining heterogeneous skills beats the best single frozen policy when picking the right starting policy for each task and handing off after stalls outweigh transition errors or premature exits. Interrupting a VLA or WAM mid-contact frequently drops objects, whereas switching only at natural skill boundaries and permitting self-loops lets strong policies finish standalone while still enabling stall recovery. We test this trade-off against start-only selection and short-horizon switching in Section~\ref{sec:experiments}.

\section{Experiments and Analysis}
\label{sec:experiments}

\begin{table}[!t]
\caption{Main comparison on RoboCasa365 (success \%, 60 paired starts).}
\label{tab:main_comparison}
\centering
\scriptsize
\renewcommand{\arraystretch}{0.87}
\setlength{\aboverulesep}{0.8pt}
\setlength{\belowrulesep}{1.0pt}
\setlength{\tabcolsep}{1.9pt}
\begin{tabular}{@{}lrrrrc@{}}
\toprule
Method & A-Seen & C-Seen & C-Unseen & All & API Tok. \\
\midrule
\multicolumn{6}{@{}l}{\emph{Online reasoning and classical planning}}\\
HexaShell (no prior skills)~\cite{gao2026hexashell} & 0.0 & 0.0 & 0.0 & 0.0 & 488k \\
RPent (GPT-6 Astra, high)$^\dagger$~\cite{zhang2026rpent,si2026pyrualean} & 80.0 & 50.0 & 15.0 & 48.3 & 1.04M \\
Planner-Only~\cite{sundaralingam2023curobo,murali2026graspgen} & 0.0 & 0.0 & 0.0 & 0.0 & 0 \\
\midrule
\multicolumn{6}{@{}l}{\emph{Single frozen Layer-1 policy}}\\
RLDX-1 (VLA)~\cite{kim2026rldx1} & 65.0 & 15.0 & 10.0 & 30.0 & 0 \\
XR-1 (VLA)~\cite{fan2025xr1} & 80.0 & 55.0 & 25.0 & 53.3 & 0 \\
Awomo-0.5I (WAM)~\cite{awomo2026report} & 80.0 & 55.0 & \underline{35.0} & 56.7 & 0 \\
Awomo-0.5V (WAM)~\cite{awomo2026report} & \textbf{85.0} & \underline{65.0} & 25.0 & \underline{58.3} & 0 \\
\midrule
\multicolumn{6}{@{}l}{\emph{Monolithic continual adaptation}}\\
VLA Continual LoRA~\cite{hu2022lora} & \textbf{85.0} & 45.0 & 15.0 & 48.3 & 0 \\
\midrule
\multicolumn{6}{@{}l}{\emph{Skill-graph composition and switching (same $\mathcal{L}$, matched budgets)}}\\
Open-Pool (short-horizon) & 10.0 & 15.0 & 0.0 & 8.3 & 0 \\
Deterministic Skill Graph & \textbf{85.0} & 55.0 & 20.0 & 53.3 & 0 \\
\method{} (start-only) & \textbf{85.0} & 60.0 & 30.0 & \underline{58.3} & 0 \\
\textbf{\method{}} (boundary) & \textbf{85.0} & \textbf{70.0} & \textbf{45.0} & \textbf{66.7} & 0 \\
\midrule
\emph{Oracle Best-of-4 (upper bound)} & \emph{95.0} & \emph{80.0} & \emph{50.0} & \emph{75.0} & \text{n/a} \\
\bottomrule
\multicolumn{6}{@{}l@{}}{\scriptsize $^\dagger$Memory-free.}
\end{tabular}
\vspace{-4pt}
\end{table}

We evaluate \method{} on 15 RoboCasa365 tasks~\cite{nasiriany2026robocasa365} across three five-task phases relative to Layer-1 pretraining: Atomic-Seen (A-Seen, e.g., \emph{OpenDrawer}), Composite-Seen (C-Seen, e.g., \emph{PrepareCoffee} and \emph{LoadDishwasher}), and Composite-Unseen (C-Unseen, e.g., \emph{PanTransfer} and \emph{WeighIngredients}). Layer~2 runs a local Qwen3.5-9B transition policy~\cite{qwen35omni} over an 18-node, 94-edge graph wrapping four visuomotor policies, motion planners, and geometric primitives. Each phase trains on seeds 0--5 without replay, and all methods are tested on the same 60 held-out paired starts across seeds 10--13 with matched horizons and no privileged state at 129.9\,ms per boundary. Questions \textbf{Q1}--\textbf{Q5} directly test hypotheses \textbf{H1}--\textbf{H3}.

{\interlinepenalty=10000\vspace{2pt}\noindent\textbf{Q1 \textbar{} H1.}\;\emph{Does boundary-level composition outperform its individual components and online agents?}\par}\nopagebreak\vspace{1pt}\nopagebreak
\textbf{Yes. Predictable skill specialization lets single-pass composition lead every baseline at zero API tokens.} In Table~\ref{tab:main_comparison}, methods without learned visuomotor policies fail on contact-rich kitchen tasks: pure motion planning struggles with noisy depth and compliance, coding harnesses without motor priors fail contact grounding, and memory-free RPent accumulates multi-step errors at high token cost. Frozen policies complement one another across regimes, with Awomo-0.5V leading C-Seen, Awomo-0.5I leading C-Unseen, and VLAs excelling on \emph{PackIdenticalLunches} and \emph{TurnOnSinkFaucet}. This specialization is predictable before execution from the task instruction alone, as simple split-level selection reaches 61.7\% above every single policy and confirms genuine specialization rather than random best-of-four variance. Unlike a deterministic graph, our single-pass transition policy adapts to visual observations at each boundary without text decoding.

\begin{table}[!t]
\caption{Continual splits (A-S/C-S/C-U \%; Ret.\ = archived retention \%).}
\label{tab:continual}
\centering
\scriptsize
\renewcommand{\arraystretch}{0.83}
\setlength{\tabcolsep}{1.05pt}
\begin{tabular}{@{}lcccccc@{}}
\toprule
Method & Ph.1 (A-S) & Ph.2 (C-S) & Ph.3 (C-U) & All & BWT & Ret. \\
\midrule
VLA Cont.\ LoRA & 85/50/25 & 85/50/25 & \textbf{85}/45/15 & 48.3 & $-$2.5 & n/a \\
Shared Global LoRA & 85/55/40 & 80/35/45 & 80/55/20 & 51.7 & $+$7.5 & 88.0/91.2 \\
\method{} (online only) & 85/45/45 & 85/50/40 & \textbf{85}/55/40 & 60.0 & $+$2.5 & \textbf{100.0} \\
\textbf{\method{}} (+ offline edit) & 85/45/45 & 85/50/40 & \textbf{85}/\textbf{70}/\textbf{45} & \textbf{66.7} & \textbf{$+$10.0} & \textbf{100.0} \\
\bottomrule
\end{tabular}
\vspace{-4pt}
\end{table}

\begin{table*}[!t]
\caption{Real-world bimanual rollout duration and online API tokens across three tabletop tasks (single completed rollout per task).}
\label{tab:real_world}
\centering
\scriptsize
\renewcommand{\arraystretch}{0.79}
\setlength{\aboverulesep}{0.9pt}
\setlength{\belowrulesep}{1.1pt}
\setlength{\tabcolsep}{0pt}
\begin{tabular*}{\textwidth}{@{\extracolsep{\fill}}lcccccccccccc@{}}
\toprule
& \multicolumn{4}{c}{Task 1: Basket Sorting} & \multicolumn{4}{c}{Task 2: Cube Stack \& Cover} & \multicolumn{4}{c}{Task 3: Bowl Nesting} \\
\cmidrule(lr){2-5} \cmidrule(lr){6-9} \cmidrule(lr){10-13}
& & \multicolumn{3}{c}{Online API Tokens (k) $\downarrow$} & & \multicolumn{3}{c}{Online API Tokens (k) $\downarrow$} & & \multicolumn{3}{c}{Online API Tokens (k) $\downarrow$} \\
\cmidrule(lr){3-5} \cmidrule(lr){7-9} \cmidrule(lr){11-13}
Method & Time (s) $\downarrow$ & In & Cache & Out & Time (s) $\downarrow$ & In & Cache & Out & Time (s) $\downarrow$ & In & Cache & Out \\
\midrule
GPT-6.2 Astra (high, direct control)~\cite{openai2026gpt62} & $\approx$850 & 3868.7 & 3729.2 & 4.6 & $\approx$1610 & 8727.1 & 8538.5 & 7.1 & $\approx$790 & 3467.1 & 3354.9 & 4.3 \\
GPT-6.2 Astra (high, w/ motion planner)~\cite{openai2026gpt62} & $\approx$450 & 472.8 & 435.8 & 1.5 & $\approx$530 & 396.9 & 364.9 & 1.6 & $\approx$350 & 272.8 & 266.1 & 1.2 \\
DeepSeek V4.1 Flash (max, w/ motion planner)~\cite{deepseek2026v41flash} & $\approx$340 & 67.8 & 59.5 & 25.6 & $\approx$450 & 87.9 & 78.2 & 32.6 & $\approx$250 & 55.5 & 48.5 & 12.0 \\
Gemini Neon (xhigh, w/ motion planner)~\cite{deepmind2026geminineon} & $\approx$410 & 411.2 & 373.0 & 25.9 & $\approx$580 & 514.0 & 471.1 & 28.9 & $\approx$370 & 280.7 & 254.5 & 15.4 \\
RPent (GPT-6 Astra, max)~\cite{zhang2026rpent} & $\approx$550 & 979.4 & 921.3 & 10.7 & $\approx$680 & 1008.7 & 989.6 & 13.7 & $\approx$510 & 682.5 & 667.9 & 10.5 \\
\midrule
\textbf{\method{}} & 101.4 & 0 & 0 & 0 & 161.2 & 0 & 0 & 0 & 96.3 & 0 & 0 & 0 \\
\bottomrule
\end{tabular*}
\vspace{-5pt}
\end{table*}

{\interlinepenalty=10000\vspace{2pt}\noindent\textbf{Q2 \textbar{} H1.}\;\emph{Why does boundary-level execution matter, and does mid-episode switching beat start-only selection?}\par}\nopagebreak\vspace{1pt}\nopagebreak
\textbf{Waiting for natural skill boundaries prevents severe contact-breaking losses, whereas mid-episode handoffs are real but not yet statistically net-positive.} Interrupting closed-loop VLAs and WAMs mid-contact under short-horizon Open-Pool switching drops objects and causes the collapse to 8.3\% in Table~\ref{tab:main_comparison}, while self-loops let converging policies continue and immediate refusals leave active neural policy state intact. Against start-only selection, which picks one initial skill and runs it uninterrupted until success or timeout, \method{} leads overall on matched starts at 66.7\% vs.\ 58.3\% yet stays short of statistical significance at McNemar $p{=}0.23$. Inspecting individual trajectories confirms the trade-off in Section~\ref{sec:aliasing}: mid-episode handoffs tie at three rescues and three losses, including a \emph{PanTransfer} start solved by no single frozen policy but offset by premature stall exits, while self-loop continuations supply the remaining edge. This motivates scaling paired starts and calibrating stall exits in Stage~2.

{\interlinepenalty=10000\vspace{2pt}\noindent\textbf{Q3 \textbar{} H2.}\;\emph{Does SafeKernel stop forgetting without losing plasticity?}\par}\nopagebreak\vspace{1pt}\nopagebreak
\textbf{Yes. SafeKernel eliminates forgetting on archived states and retains held-out performance where shared adapters degrade.} In Table~\ref{tab:continual}, VLA Continual LoRA overwrites motor features and suffers negative backward transfer, while Shared Global LoRA spares motor control yet lets unbounded Layer-2 updates erode archived retention to 88.0\%--91.2\%. SafeKernel avoids both issues via fixed embeddings, radius clamping, and frozen phase experts, maintaining 100\% archived retention, keeping A-Seen stable at 85\%, and preserving unbiased $E_0$ fallback before Phase~3 sees C-Unseen. Neither \emph{online only} nor \emph{+ offline edit} replays earlier splits, and Layer-3 edit validation runs strictly on Phase-3 training starts. The Phase-2 to Phase-3 C-Seen gain under \emph{online only} comes from shared boundary features, whereas the further C-Seen increase under \emph{+ offline edit} never triggers the promoted guard edit on held-out starts and reflects WAM rollout variance across fresh checkpoint evaluations rather than past-phase leakage. Restricting local updates to positive wins is essential: adding negative updates degrades archived preferences, drops overall success to 46.7\%, and suppresses Awomo-0.5V at episode start.

{\interlinepenalty=10000\vspace{2pt}\noindent\textbf{Q4 \textbar{} H3.}\;\emph{Can offline graph edits repair ambiguous failures safely?}\par}\nopagebreak\vspace{1pt}\nopagebreak
\textbf{Menu-preserving edits prevent regressions on past tasks, with the largest gains when baseline skill coverage is weaker.} Radius clamping protects nearby archived states but cannot separate conflicting actions that land on nearly the same embedding. Including execution history disambiguates many retries, and unresolved collisions are sent to Layer~3 while enforcing unchanged candidate menus for archived states. On a single-VLA skill pool, a valid DeepSeek~V4.1~Flash edit passes dev validation with 2 wins against 1 loss over 10 starts while menu-altering proposals are rejected, keeping all 71 archived states intact. On the full library, two non-improving DeepSeek proposals and a zero-gain human baseline are rejected, whereas a GPT-6.2~Astra guard split passes Phase-3 validation with 2 wins against 1 loss over 15 starts, leaves all 278 archived states unchanged, and maintains 66.7\% held-out success. The modest full-library gain reflects strong baseline coverage under conservative gating.

\begin{figure}[!htbp]
\centering
\includegraphics[width=\columnwidth]{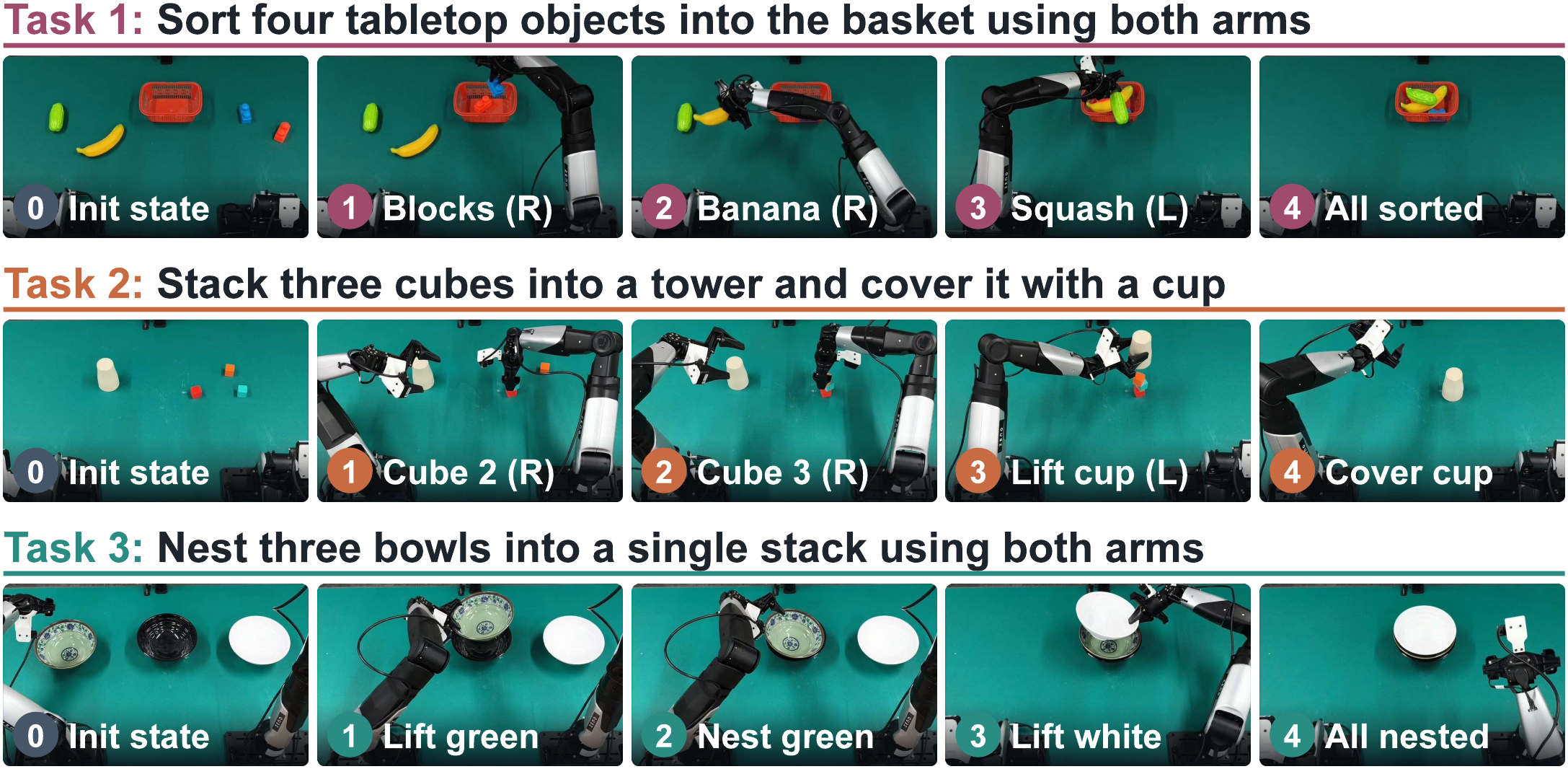}
\vspace{-1.3em}
\caption{\textbf{Zero-shot physical bimanual manipulation.} \method{} chains multi-stage skills using only onboard RGB-D and proprioception.}
\label{fig:real_world_tasks}
\vspace{-4pt}
\end{figure}

{\interlinepenalty=10000\vspace{2pt}\noindent\textbf{Q5 \textbar{} H3.}\;\emph{Does the single-pass transition policy transfer to real bimanual hardware?}\par}\nopagebreak\vspace{1pt}\nopagebreak
\textbf{Yes. Zero-shot deployment of base policy $E_0$ runs 2.6$\times$--5.4$\times$ faster than skill-calling cloud agents and 8.2$\times$--10.0$\times$ faster than direct control at zero API tokens.} Conditioning solely on onboard RGB-D, proprioception, history, and the instruction lets base policy $E_0$ transfer directly to physical bimanual hardware without on-robot fine-tuning across three tabletop tasks in Fig.~\ref{fig:real_world_tasks}: bimanual basket sorting, stacking three cubes under a cup, and nesting three bowls. Skill-calling cloud baselines in Table~\ref{tab:real_world} invoke the same frozen Layer-1 primitives from Section~\ref{sec:macro_exec} yet incur multi-second cloud delays and up to 1.0M API tokens per rollout, while removing those primitives under direct control inflates rollouts to $\approx$790--1610\,s and 3.5M--8.7M tokens. Local single-pass scoring eliminates network and decoding latency, leaving multi-trial success rates and on-robot adaptation to Stage~2.

\section{Conclusion and Stage~2 Plan}
\label{sec:conclusion}

\method{} links offline coding agents with a frozen library of heterogeneous robot skills through a human-readable skill graph. Pairing a single-pass boundary transition policy over history, SafeKernel's compact continual memory with base policy fallback, and menu-preserving offline edits under one conflict rule composes diverse policies at zero API tokens, retains archived decisions, and transfers zero-shot to real hardware.

Our Stage~2 plan tests \textbf{H1}--\textbf{H3} across four controlled studies. First, to test when switching helps or hurts under \textbf{H1}, we will scale paired starts, calibrate stall exits, and run paired continuation and handoff rollouts from identical states across contact, post-contact boundaries, and stalls, reporting rescues, losses, and confidence intervals across VLAs, WAMs, and planners. Second, for \textbf{H2}, we will isolate start-only selection with self-loops and test SafeKernel over longer and permuted phases against orthogonal adapters and replay with matched memory to measure retention and crowding limits. Third, for \textbf{H3}, we will audit offline edits across editors and libraries as conflict density rises, testing whether structural edits gain over local updates on unseen layouts. Fourth, we will evaluate multi-trial real-world success against harnesses with memory alongside on-robot adaptation and repair.

\clearpage
\setlength{\bibsep}{0pt plus 0.2ex}
\renewcommand{\bibpreamble}{\interlinepenalty=10000\linespread{0.94}\selectfont}
\bibliographystyle{IEEEtranN}
\bibliography{references}

\begin{thebibliography}{36}
\providecommand{\natexlab}[1]{#1}
\providecommand{\url}[1]{#1}
\csname url@samestyle\endcsname
\providecommand{\newblock}{\relax}
\providecommand{\bibinfo}[2]{#2}
\providecommand{\BIBentrySTDinterwordspacing}{\spaceskip=0pt\relax}
\providecommand{\BIBentryALTinterwordstretchfactor}{4}
\providecommand{\BIBentryALTinterwordspacing}{\spaceskip=\fontdimen2\font plus
\BIBentryALTinterwordstretchfactor\fontdimen3\font minus
  \fontdimen4\font\relax}
\providecommand{\BIBforeignlanguage}[2]{{%
\expandafter\ifx\csname l@#1\endcsname\relax
\typeout{** WARNING: IEEEtranN.bst: No hyphenation pattern has been}%
\typeout{** loaded for the language `#1'. Using the pattern for}%
\typeout{** the default language instead.}%
\else
\language=\csname l@#1\endcsname
\fi
#2}}
\providecommand{\BIBdecl}{\relax}
\BIBdecl

\bibitem[Nasiriany et~al.(2024)Nasiriany, Maddukuri, Zhang, Parikh, Lo, Joshi,
  Mandlekar, and Zhu]{nasiriany2024robocasa}
S.~Nasiriany, A.~Maddukuri, L.~Zhang \emph{et~al.}, ``{RoboCasa: Large-Scale
  Simulation of Household Tasks for Generalist Robots},'' in \emph{Proc. RSS},
  2024.

\bibitem[Nasiriany et~al.(2026)Nasiriany, Nasiriany, Maddukuri, and
  Zhu]{nasiriany2026robocasa365}
S.~Nasiriany, S.~Nasiriany, A.~Maddukuri, and Y.~Zhu, ``{RoboCasa365: A
  Large-Scale Simulation Framework for Training and Benchmarking Generalist
  Robots},'' in \emph{ICLR}, 2026.

\bibitem[Black et~al.(2025)Black, Brown, Driess, Esmail, Equi, Finn, Fusai,
  Groom, Hausman, Ichter, Jakubczak, Jones, Ke, Levine, Li-Bell, Mothukuri,
  Nair, Pertsch, Shi, Tanner, Vuong, Walling, Wang, and
  Zhilinsky]{black2025pi0}
K.~Black, N.~Brown, D.~Driess \emph{et~al.}, ``{$\pi_0$: A
  Vision-Language-Action Flow Model for General Robot Control},'' in
  \emph{Proc. RSS}, 2025.

\bibitem[Fan et~al.(2025)Fan, Wu, Che, Wang, Wu, Liao, Liu, Zhang, Zhao, Xu,
  Li, Liu, Zhang, Wan, and Tang]{fan2025xr1}
S.~Fan, K.~Wu, Z.~Che \emph{et~al.}, ``{XR-1: Towards Versatile
  Vision-Language-Action Models via Learning Unified Vision-Motion
  Representations},'' \emph{arXiv preprint arXiv:2511.02776}, 2025.

\bibitem[Kim et~al.(2026)Kim, Jang, Koo, Jang, Kim, Kim, Shin, and {RLWRLD
  Team}]{kim2026rldx1}
D.~Kim, H.~Jang, M.~Koo \emph{et~al.}, ``{RLDX-1 Technical Report},''
  \emph{arXiv preprint arXiv:2605.03269}, 2026.

\bibitem[{Awomo-WAM Team}(2026)]{awomo2026report}
{Awomo-WAM Team}, ``{Awomo-0.5 Technical Report},'' Westlake Digital
  Intelligence, Tech. Rep., 2026.

\bibitem[Hu et~al.(2022)Hu, Shen, Wallis, Allen-Zhu, Li, Wang, Wang, and
  Chen]{hu2022lora}
E.~J. Hu, Y.~Shen, P.~Wallis \emph{et~al.}, ``{LoRA: Low-Rank Adaptation of
  Large Language Models},'' in \emph{ICLR}, 2022.

\bibitem[Kirkpatrick et~al.(2017)Kirkpatrick, Pascanu, Rabinowitz, Veness,
  Desjardins, Rusu, Milan, Quan, Ramalho, Grabska-Barwi{\'n}ska, Hassabis,
  Clopath, Kumaran, and Hadsell]{kirkpatrick2017ewc}
J.~Kirkpatrick, R.~Pascanu, N.~C. Rabinowitz \emph{et~al.}, ``{Overcoming
  Catastrophic Forgetting in Neural Networks},'' \emph{PNAS}, vol. 114, no.~13,
  pp. 3521--3526, 2017.

\bibitem[Wang et~al.(2023)Wang, Chen, Ge, Xia, Bao, Zheng, Zhang, Gui, and
  Huang]{wang2023olora}
X.~Wang, T.~Chen, Q.~Ge \emph{et~al.}, ``{Orthogonal Subspace Learning for
  Language Model Continual Learning},'' in \emph{Findings of EMNLP}, 2023, pp.
  10\,658--10\,671.

\bibitem[Liang et~al.(2023)Liang, Huang, Xia, Xu, Hausman, Ichter, Florence,
  and Zeng]{liang2022code}
J.~Liang, W.~Huang, F.~Xia \emph{et~al.}, ``{Code as Policies: Language Model
  Programs for Embodied Control},'' in \emph{Proc. ICRA}, 2023, pp. 9493--9500.

\bibitem[Gao et~al.(2026)Gao, Zeng, Zhou, Ge, Shangguan, Wang, Wan, Zheng, Zhu,
  Li, Wu, Wang, He, Jia, Wu, and He]{gao2026hexashell}
H.~Gao, J.~Zeng, A.~Zhou \emph{et~al.}, ``{HexaShell: A Universal Harness for
  Robot Coding Agents in Simulation and the Real World},'' \emph{arXiv preprint
  arXiv:2610.23479}, 2026.

\bibitem[Chen et~al.(2026)Chen, Xie, Fu, Yu, Pacini, Bajamahal, Kim, Drake,
  Kim, Xue, Francis, Juette, Schaldenbrand, Seker, Wickramarachchi, Yoo, Wang,
  Murali, Sundaralingam, Sastry, Zhu, Fan, Huang, and Goldberg]{chen2026gap}
K.~Chen, S.~Xie, L.~Fu \emph{et~al.}, ``{GaP: A Graph-as-Policy Multi-Agent
  Self-Learning Harness for Variational Automation Tasks},'' in \emph{Proc.
  CoRL}, 2026.

\bibitem[Shi et~al.(2026)Shi, Yuan, and Liu]{shi2026psn}
H.~Shi, X.~Yuan, and B.~Liu, ``{Evolving Programmatic Skill Networks},'' in
  \emph{COLM}, 2026.

\bibitem[Li et~al.(2026)Li, Mishra, Liu, Tao, Kumar, Gray, Wickramarachchi,
  Francis, Scherer, and Silver]{li2026resync}
B.~Li, M.~Mishra, Y.~I. Liu \emph{et~al.}, ``{Recover, Discover, Plan: Learning
  Skills and Concepts from Robot Failures},'' in \emph{Proc. CoRL}, 2026.

\bibitem[Sundaralingam et~al.(2023)Sundaralingam, Hari, Fishman, Garrett, van
  Wyk, Blukis, Millane, Oleynikova, Handa, Ramos, Ratliff, and
  Fox]{sundaralingam2023curobo}
B.~Sundaralingam, S.~K.~S. Hari, A.~Fishman \emph{et~al.}, ``{CuRobo:
  Parallelized Collision-Free Robot Motion Generation},'' in \emph{Proc. ICRA},
  2023, pp. 8112--8119.

\bibitem[Murali et~al.(2026)Murali, Sundaralingam, Chao, Yuan, Yamada, Carlson,
  Ramos, Birchfield, Fox, and Eppner]{murali2026graspgen}
A.~Murali, B.~Sundaralingam, Y.-W. Chao \emph{et~al.}, ``{GraspGen: A
  Diffusion-Based Framework for 6-DOF Grasping with On-Generator Training},''
  in \emph{Proc. ICRA}, 2026.

\bibitem[Lopez-Paz and Ranzato(2017)]{lopezpaz2017gem}
D.~Lopez-Paz and M.~Ranzato, ``{Gradient Episodic Memory for Continual
  Learning},'' in \emph{NeurIPS}, vol.~30, 2017, pp. 6467--6476.

\bibitem[Wang et~al.(2022)Wang, Zhang, Lee, Zhang, Sun, Ren, Su, Perot, Dy, and
  Pfister]{wang2022l2p}
Z.~Wang, Z.~Zhang, C.-Y. Lee \emph{et~al.}, ``{Learning to Prompt for Continual
  Learning},'' in \emph{Proc. CVPR}, 2022, pp. 139--149.

\bibitem[Sutton et~al.(1999)Sutton, Precup, and Singh]{sutton1999options}
R.~S. Sutton, D.~Precup, and S.~Singh, ``{Between MDPs and semi-MDPs: A
  framework for temporal abstraction in reinforcement learning},''
  \emph{Artificial Intelligence}, vol. 112, no. 1--2, pp. 181--211, 1999.

\bibitem[Colledanchise and {\"O}gren(2017)]{colledanchise2017bt}
M.~Colledanchise and P.~{\"O}gren, ``{How Behavior Trees Modularize Hybrid
  Control Systems and Generalize Sequential Behavior Compositions, the
  Subsumption Architecture, and Decision Trees},'' \emph{IEEE Trans. Robot.},
  vol.~33, no.~2, pp. 372--389, 2017.

\bibitem[Huang et~al.(2019)Huang, Nair, Xu, Zhu, Garg, Fei-Fei, Savarese, and
  Niebles]{huang2019ntg}
D.-A. Huang, S.~Nair, D.~Xu \emph{et~al.}, ``{Neural Task Graphs: Generalizing
  to Unseen Tasks from a Single Video Demonstration},'' in \emph{Proc. CVPR},
  2019, pp. 8565--8574.

\bibitem[Xue et~al.(2024)Xue, Razmjoo, Shetty, and Calinon]{xue2024lsp}
T.~Xue, A.~Razmjoo, S.~Shetty, and S.~Calinon, ``{Logic-Skill Programming: An
  Optimization-based Approach to Sequential Skill Planning},'' in \emph{Proc.
  RSS}, 2024.

\bibitem[Zhai et~al.(2026)Zhai, Huang, Wu, Zhao, Yu, Ren, Hao, and
  Soh]{zhai2026skillvla}
X.~Zhai, Z.~Huang, L.~Wu \emph{et~al.}, ``{SkillVLA: Tackling Combinatorial
  Diversity in Dual-Arm Manipulation via Skill Reuse},'' in \emph{Proc. RSS},
  2026.

\bibitem[Ichter et~al.(2023)Ichter, Brohan, Chebotar, Finn, Hausman, Herzog,
  Ho, Ibarz, Irpan, Jang, Julian, Kalashnikov, Levine, Lu, Parada, Rao,
  Sermanet, Toshev, Vanhoucke, Xia, Xiao, Xu, Yan, Brown, Ahn, Cortes, Sievers,
  Tan, Xu, Reyes, Rettinghouse, Quiambao, Pastor, Luu, Lee, Kuang, Jesmonth,
  Joshi, Jeffrey, Ruano, Hsu, Gopalakrishnan, David, Zeng, and
  Fu]{ahn2022saycan}
B.~Ichter, A.~Brohan, Y.~Chebotar \emph{et~al.}, ``{Do As I Can, Not As I Say:
  Grounding Language in Robotic Affordances},'' in \emph{Proc. CoRL}, 2023, pp.
  287--318.

\bibitem[Huang et~al.(2026)Huang, Hu, Li, Qi, Xiao, Zhang, Coates, Cao, and
  Zhang]{huang2026roboharness}
J.~Huang, Y.~Hu, Z.~Li \emph{et~al.}, ``{RoboHarness: Memory-Driven
  Orchestration of Heterogeneous Robot Policies for Long-Horizon Planning},''
  \emph{arXiv preprint arXiv:2607.18060}, 2026.

\bibitem[Zhang et~al.(2026)Zhang, Zhang, Gao, Li, Liu, Zhu, Qiu, Yan, Liu,
  Tang, Fang, Nie, Wei, Wang, Ding, and Yu]{zhang2026rpent}
Y.~Zhang, H.~Zhang, F.~Gao \emph{et~al.}, ``{Harness VLA: Steering Frozen VLAs
  into Reliable Manipulation Primitives via Memory-Guided Agents},''
  \emph{arXiv preprint arXiv:2607.08448}, 2026.

\bibitem[Das et~al.(2026{\natexlab{a}})Das, Prajapati, Anwar, and
  Thomason]{das2026swap}
M.~Das, A.~Prajapati, A.~Anwar, and J.~Thomason, ``{SWAP: Stepwise Action
  Policy Routing for Vision-Language-Action Models},'' \emph{arXiv preprint
  arXiv:2610.06926}, 2026.

\bibitem[Das et~al.(2026{\natexlab{b}})Das, Jazayeri, Cho, Takbir, Aravinthan,
  and Dutt]{das2026asyncmixvla}
T.~Das, K.~Jazayeri, Y.~Cho, N.~Takbir, A.~Aravinthan, and N.~Dutt,
  ``{AsyncMixVLA: Runtime Asynchronous Robot Policy Switching for Adaptation to
  Dynamic Environments},'' \emph{arXiv preprint arXiv:2611.28585}, 2026.

\bibitem[Liu et~al.(2023)Liu, Bahety, and Song]{liu2023reflect}
Z.~Liu, A.~Bahety, and S.~Song, ``{REFLECT: Summarizing Robot Experiences for
  Failure Explanation and Correction},'' in \emph{Proc. CoRL}, 2023, pp.
  3468--3484.

\bibitem[Ding et~al.(2026)Ding, Mi, Huang, Wang, Zhang, Hao, Chen, Li, Zheng,
  Guo, Wang, Li, Wu, Liu, and Cao]{ding2026zetta}
X.~Ding, L.~Mi, M.~Huang \emph{et~al.}, ``{Zetta: An Efficient Closed-Loop
  Embodied Harness for Self-Evolving Physical Intelligence},'' \emph{arXiv
  preprint arXiv:2608.16590}, 2026.

\bibitem[Sun et~al.(2026)Sun, Li, Li, Liu, Wang, and Chen]{sun2026reskill}
Z.~Sun, Z.~Li, Z.~Li, W.~Liu, X.~Wang, and F.~Chen, ``{ReSkill: Selective
  Self-Improvement for Robot Manipulation},'' \emph{arXiv preprint
  arXiv:2611.10510}, 2026.

\bibitem[{Qwen Team}(2026)]{qwen35omni}
{Qwen Team}, ``{Qwen3.5-Omni Technical Report},'' \emph{arXiv preprint
  arXiv:2604.15804}, 2026.

\bibitem[Si et~al.(2026)Si, Bi, Yang, Ni, Huang, Wang, Jiang, Zhang, Ruan,
  Zhang, Wang, Li, Feng, Dong, and Zhou]{si2026pyrualean}
R.~Si, J.~Bi, S.~Yang \emph{et~al.}, ``{Fewer Tokens, Better Action: GPT-6
  Astra Robot Agents with 14\% Higher Success Rate but 65\% Fewer Tokens},''
  \emph{arXiv preprint arXiv:2610.01939}, 2026.

\bibitem[{OpenAI}(2026)]{openai2026gpt62}
{OpenAI}, ``{GPT-6.2 System Card},'' OpenAI, Tech. Rep., 2026.

\bibitem[{DeepSeek-AI}(2026)]{deepseek2026v41flash}
{DeepSeek-AI}, ``{DeepSeek-V4.1-Flash: Pushing the Limits of KV Cache
  Compression},'' \emph{arXiv preprint arXiv:2609.19969}, 2026.

\bibitem[{Google DeepMind}(2026)]{deepmind2026geminineon}
{Google DeepMind}, ``{Gemini 4 Neon Model Card},'' Google DeepMind, Tech. Rep.,
  2026.

\end{thebibliography}
\end{document}